\documentclass[sigconf]{acmart}

\acmConference[CVMP 2026]{the 23rd ACM SIGGRAPH European Conference on
Visual Media Production}{Dec.\ 8--9}{London, UK}
\acmYear{2026}
\copyrightyear{2026}
\setcopyright{none}

\usepackage{graphicx}
\usepackage{subfig}
\usepackage{multirow}

\begin{document}


\begin{teaserfigure}
\centering
  \includegraphics[width=0.9\linewidth]{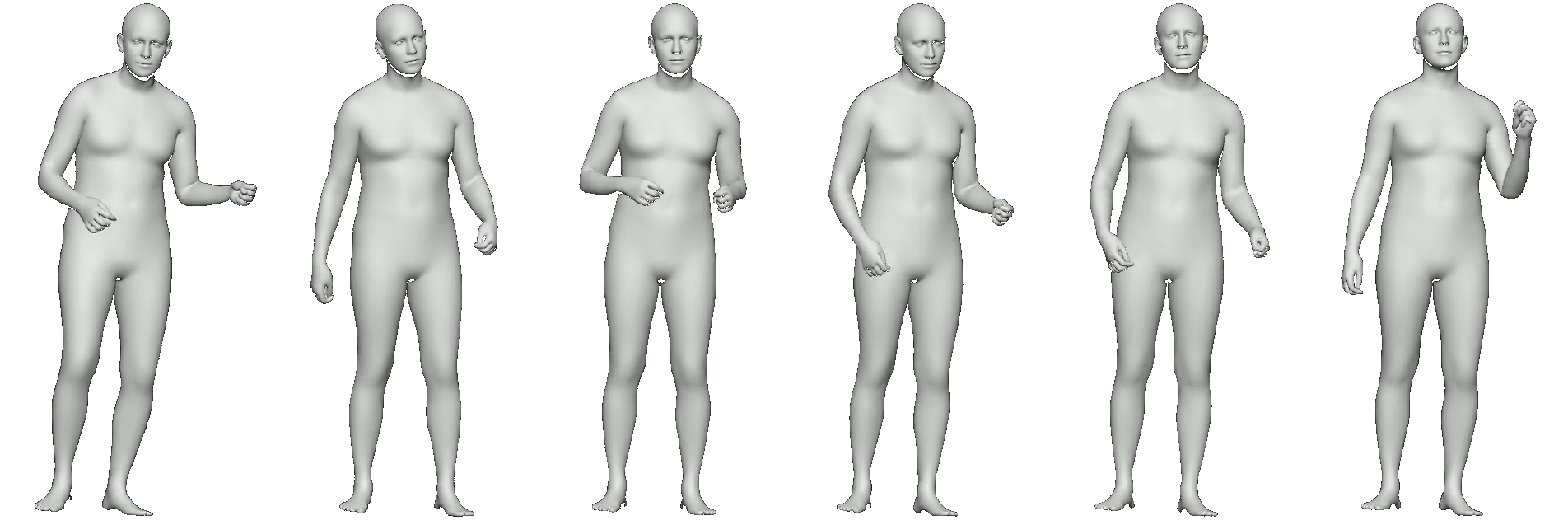}
  \caption{Synthesized gestures from text and speech.}
  \label{fig:teaser}
\end{teaserfigure}


\author{Fahad Ahmad}
\affiliation{%
  \institution{FU Berlin}
  \city{Berlin}
  \country{Germany}}
\email{fahadcse.ahmad@gmail.com}

\author{Peter Eisert}
\affiliation{%
  \institution{Fraunhofer HHI \& Humboldt Univ.}
  \city{Berlin}
  \country{Germany}}
\email{peter.eisert@hhi.fraunhofer.de}

\author{Anna Hilsmann}
\affiliation{%
  \institution{Fraunhofer HHI}
  \city{Berlin}
  \country{Germany}}
\email{anna.hilsmann@hhi.fraunhofer.de}



\title{SAGE: Semantic-Aware Gesture gEneration from Multi-modal Encoders}




\begin{abstract}
Co-speech gestures are essential for expressive virtual humans, yet generating semantically meaningful gestures, i.e.~the iconic, metaphoric, and deictic movements that convey aspects of spoken content, remains challenging. While recent methods generate convincing beat gestures, semantic gestures are underrepresented in motion-capture corpora and require language understanding that is difficult to learn from only a few dozen hours of paired speech-motion training data. 
We address semantic gesture generation from a representation-learning perspective. Instead of learning semantic representations solely from limited gesture corpora, we leverage pretrained speech and language foundation models and adaptively fuse prosodic and semantic cues for gesture synthesis.  This improves gesture realism by 3.6\% (Fréchet Gesture Distance 0.55 → 0.53) over the state-of-the-art EMAGE baseline while preserving speech synchrony. 
Beyond semantic conditioning, we systematically investigate the role of the underlying discrete motion representation by comparing a learned-codebook tokenizer (VQ-VAE) with parameter-free Finite Scalar Quantization (FSQ). Our results reveal a counterintuitive trade-off: although FSQ reconstructs motion substantially more accurately (up to 43.6\% lower vertex error), it consistently produces less realistic gestures. This demonstrates that representations optimized for motion reconstruction are not necessarily well suited for generative modeling. Together, our findings identify two distinct bottlenecks in semantic gesture generation: representing semantic meaning and the representation of motion itself. Addressing either representation in isolation is insufficient, highlighting the need to jointly consider semantic and motion representations when designing realistic co-speech gesture generation systems.
\end{abstract}


\maketitle

\section{Introduction}

Virtual humans are increasingly expected to communicate naturally through co-speech gestures. While beat gestures reflect speech rhythm, semantic gestures convey linguistic meaning through movements such as pointing or depicting object shape. These meaning-bearing gestures are essential for effective, engaging, and trustworthy interaction. However while recent methods achieve convincing beat gestures, they continue to struggle to generate semantic gestures such as iconic, metaphoric, and deictic movements. A fundamental challenge is that semantic gesture generation requires learning two distinct mappings: from language to semantic representations, and from semantic representations to human motion. Current gesture datasets provide only a few tens of hours of paired motion capture, in which semantic gestures occur only sparsely due to their long-tail distribution. As a result, the available supervision is limited for both learning semantic representations and associating them with meaningful gestures, making semantic gesture generation substantially more difficult than modeling prosodic beat gestures.

Rather than learning semantic representations from the limited gesture corpus, we argue that they can be transferred from large pretrained speech and language models. Such models already provide rich contextual representations learned from corpora that are several orders of magnitude larger than currently available gesture datasets.

WavLM~\cite{wavlm} provides speaker-invariant speech representations learned from 960 hours of audio while Llama2~\cite{llama2} captures semantic structure from trillions of tokens of text. We therefore incorporate frozen WavLM and Llama2 encoders, and use their representations as inputs to the gesture generation model. Keeping these encoders frozen preserves their pretrained representations while allowing the trainable network to focus on learning the mapping from multimodal speech and language representations to human motion. A learned cross-attention module further learns how to combine speech and textual information over time.

Building on the EMAGE~\cite{emage} framework, we investigate two complementary questions: \textit{How can semantic knowledge be transferred effectively to gesture generation?} and \textit{How does the choice of discrete motion representation affect generative performance?} The first motivates our foundation-model-based semantic representation learning, while the second leads to a systematic analysis of motion tokenization and reveals a previously overlooked trade-off between motion reconstruction and gesture realism. Our contributions are:

\begin{itemize}

\item \textbf{Transferring semantic knowledge from pretrained foundation models}. We show that semantic gesture generation benefits from transferring speech and language representations from frozen WavLM and Llama2 encoders instead of learning task-specific encoders. This improves gesture realism by 11.6\% in FGD ~\cite{fgd} while maintaining strong speech synchrony ($BC \geq 0.75$).
\item \textbf{Adaptive integration of prosodic and semantic cues}: We align audio and text at the motion frame rate and fuse them with cross-attention that weights the modalities by context. Cross-attention reaches 0.53 FGD, 3.6\% better than the EMAGE baseline.
\item \textbf{A reconstruction–learnability trade-off in motion tokenization}: We systematically compare VQ-VAE~\cite{vqvae} and FSQ~\cite{fsq} based motion tokenizers and uncover a counterintuitive trade-off: although FSQ wins decisively on reconstruction and code utilization, VQ-VAE produces more realistic gestures. Our analysis suggests that reconstruction fidelity alone is insufficient for evaluating motion tokenizers.

\end{itemize}
\section{Related Work}


\label{sec:related}

\subsection{Co-speech gesture datasets}
\label{sec:related-data}
Gesture corpora divide into pseudo-labeled and motion-captured sets.
Pseudo-labeled corpora such as Speech2Gesture~\cite{speech2gesture} and the
TED dataset~\cite{ted} extract pose from video and scale efficiently, but inherit
pose-estimation errors on the order of centimeters. Motion-captured corpora
such as Trinity~\cite{trinity}, TalkingWithHands~\cite{talkingwithhands}, and
ZeroEGGS~\cite{zeeg} are accurate to fractions of a millimeter, yet remain small
and speaker-limited. BEAT~\cite{beat} unifies full-body mocap with ARKit facial capture, and BEAT2~\cite{emage} adds SMPL-X mesh geometry. We use BEAT2 in our work because it is the only corpus that combines mesh-level accuracy, $25$ speakers, and synchronized audio and transcripts.

\subsection{Co-speech gesture generation}
\label{sec:related-gen}
The field moves from rule-based mappings between prosody and predefined templates~\cite{rulebased}, through statistical models constrained by fixed motion vocabularies~\cite{statistical1, statistical2}, to deep end-to-end synthesis with MLPs~\cite{deepmlp}, CNNs~\cite{deepcnn}, RNNs~\cite{deeprnn}, and transformers~\cite{transformer}. Deterministic networks tend to collapse to mean poses, which motivates generative approaches, e.g.~using GANs~\cite{moreno}, VAEs~\cite{vae_gest}, VQ-VAEs~\cite{vqvae_gest}, normalizing flows~\cite{trinity}, and diffusion~\cite{diffusion}, that sample diverse trajectories aligned with speech. More recent systems inject semantic guidance through large language models~\cite{gesgpt,semgest,llanimation}. These methods demonstrate the importance of semantic information, but they still learn language understanding \emph{inside} the gesture model, and they lack a learned mechanism that balances prosody against semantics frame by frame. We address both gaps by inheriting language understanding from frozen encoders and learning the balance with cross-attention.

\subsection{Discrete motion representations}
\label{sec:related-tok}
Tokenizing motion into discrete codes enables transformer-based, stochastic
generation. VQ-VAE~\cite{vqvae} learns an adaptive codebook whose frequent
entries capture common gesture primitives, producing low-entropy token
streams; this aids generation but underuses the codebook and risks collapse.
Finite Scalar Quantization (FSQ)~\cite{fsq} replaces the learned codebook with
fixed scalar bins, guaranteeing uniform code use and high reconstruction
fidelity. First approaches have also used FSQ for human motion modeling \cite{fan2025}. Whether its reconstruction
advantage carries over to \emph{generation} is precisely the question our
tokenizer analysis answers (Sec.~\ref{sec:exp}).

\subsection{Masked representation learning}
\label{sec:related-masked}
Masked modeling yields strong representations by reconstructing hidden content,
from BERT~\cite{bert} in language to MAE~\cite{mae} in vision and
MotionBERT~\cite{motionbert} in motion. EMAGE~\cite{emage} brings masked
prediction into the multimodal gesture setting. We adopt its masked
transformer and change what feeds it: frozen foundation-model features in
place of trainable task-specific encoders.


\section{Method}
\label{sec:method}

In this section, we present SAGE, our new semantic-aware gesture generation model. We build upon the EMAGE framework~\cite{emage}, which generates co-speech SMPL-X~\cite{smplx} gestures and FLAME~\cite{flame} expressions. We investigate three aspects that are central to semantic gesture generation: semantic representation learning, multimodal fusion, and discrete motion representation. Specifically, we introduce pretrained speech and language encoders (Sec.~\ref{sec:enc}), an adaptive cross-attention fusion module (Sec.~\ref{sec:enc}), and study the impact of the underlying motion tokenizer (Sec.~\ref{sec:tokenizer}). All remaining components are kept unchanged to isolate the effect of each contribution.

\begin{figure*}[t]
  \centering
  \includegraphics[width=\textwidth]{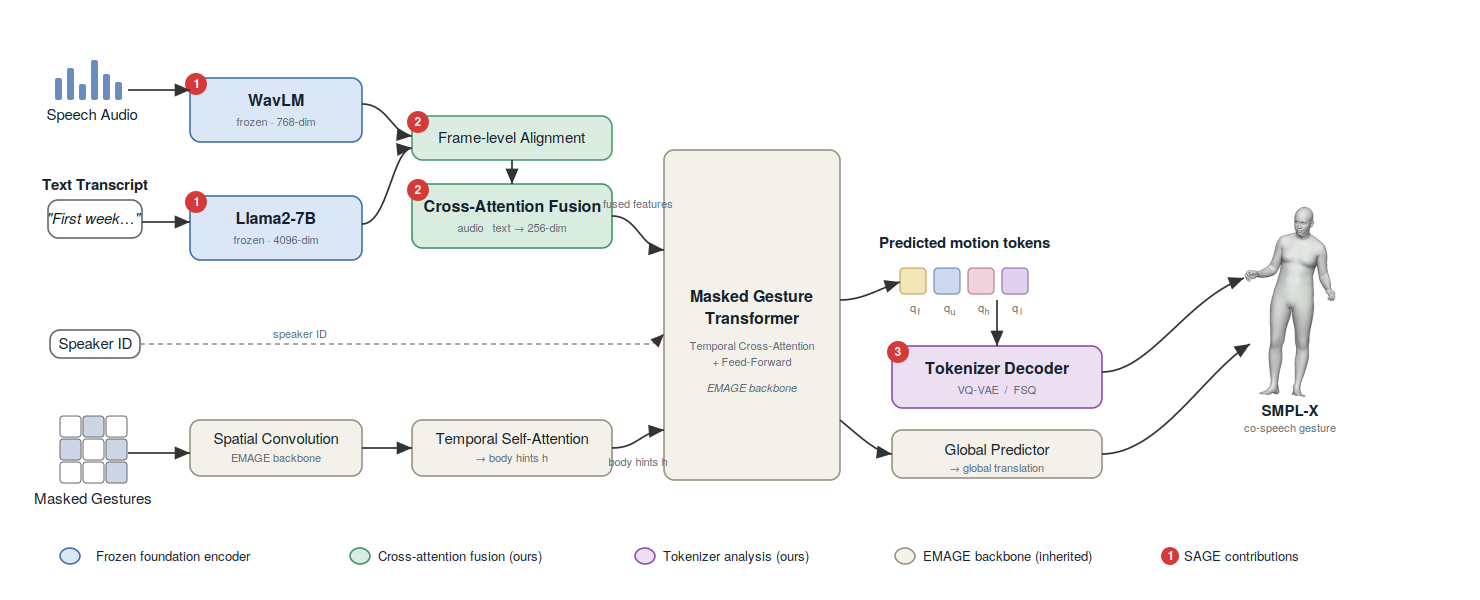}
  \caption{Overview of SAGE. Speech audio is encoded by a frozen WavLM and
  the transcript by a frozen Llama2. The two streams are aligned at the motion
  frame rate and fused by concatenation or cross-attention. A masked
  transformer predicts discrete motion tokens, which a region-specific
  tokenizer (VQ-VAE or FSQ) decodes to SMPL-X pose.}
  \label{fig:overview}
\end{figure*}

Fig.~\ref{fig:overview} shows an overview of our method. Frozen pretrained encoders produce per-frame audio and text features. A masked transformer predicts discrete motion tokens conditioned on those features, and modality-specific tokenizers decode (Fig.~\ref{fig:overview}, right)  the tokens to SMPL-X pose for the face, upper body, hands, and lower body.
Sections~\ref{sec:enc}--\ref{sec:tokenizer} describe the three components.

\subsection{Representation and baseline}
\label{sec:rep}

Each gesture frame is a sequence
\begin{equation}
  g \in \mathbb{R}^{\,T \times (55 \times 6 + 100 + 6 + 4\times3)},
\end{equation} comprising $55$ joint rotations in Rot6D
representation, $\mathbb{R}^{100}$ FLAME~\cite{flame} expression parameters, 4 $\mathbb{R}^{3}$ foot-contact labels, and a $\mathbb{R}^{6}$ global translation.

EMAGE~\cite{emage} (Expressive Masked Audio-Conditioned Gesture Modeling) is the current state of the art for holistic co-speech gesture generation, and we adopt it as our backbone. It is trained on two complementary objectives. A masked-gesture-reconstruction path learns robust body-motion representations:
gestures are spatially and temporally masked at a ratio annealed up to $95\%$, a spatial-convolution encoder and temporal self-attention compress the unmasked frames into body hints $h$, and a temporal cross-attention decoder reconstructs the masked latents. An audio-conditioned path then fuses these body hints with speech features to generate motion. Speech is processed by Content-Rhythm Attention (CRA) modules that merge prosodic rhythm, extracted by a temporal convolutional network, with semantic content from transcript embeddings, using self-attention to weight the two per frame; separate CRA encoders serve the face and body streams. Motion is discretized by four region-specific VQ-VAE tokenizers, i.e.~for the face, upper body, hands, and lower body, yielding a compositional token set $\{q_f, q_u, q_h, q_l\}$ that prevents frequent motions from dominating subtle, semantically important ones. At inference, a transformer predicts these tokens, the VQ decoders reconstruct local motion, and a global motion predictor estimates body
translation, which together produce the final SMPL-X gesture. SAGE retains the masked transformer, the region-separated tokenization, and the decoding stack, and modifies only the speech and text encoders (Sec.~\ref{sec:enc}), their fusion (Sec.~\ref{sec:enc}), and the quantizer (Sec.~\ref{sec:tokenizer}).

\subsection{Semantic encoding and multimodal fusion}
\label{sec:enc}

This section describes the first two stages of the SAGE pipeline in Figure~\ref{fig:overview}: semantic encoding (Fig.~\ref{fig:overview}, left) and multimodal fusion (Fig.~\ref{fig:overview}, center), which together are an improvement over
EMAGE's trainable content--rhythm encoders.

To leverage rich semantic representations without requiring them to be learned from the limited gesture corpus, we incorporate pretrained foundation models for both speech and text. Specifically, we use a frozen WavLM~\cite{wavlm} audio encoder and a frozen Llama2-7B~\cite{llama2} text encoder instead of the trainable encoders used in EMAGE. WavLM produces $768$-dimensional speech embeddings, which are temporally resampled from $16$~kHz to the $30$~fps motion frame rate, while Llama2 provides $4096$-dimensional contextual word embeddings. Both encoders remain frozen during training, allowing the model to exploit representations learned from substantially larger speech and text corpora than BEAT2, while focusing the trainable capacity on mapping the multimodal representations to gesture motion. A lightweight per-modality head (layer normalization, linear projection, and dropout) maps both feature streams into a shared $256$-dimensional embedding space.

\begin{figure}[t]
  \centering
  \includegraphics[width=\linewidth]{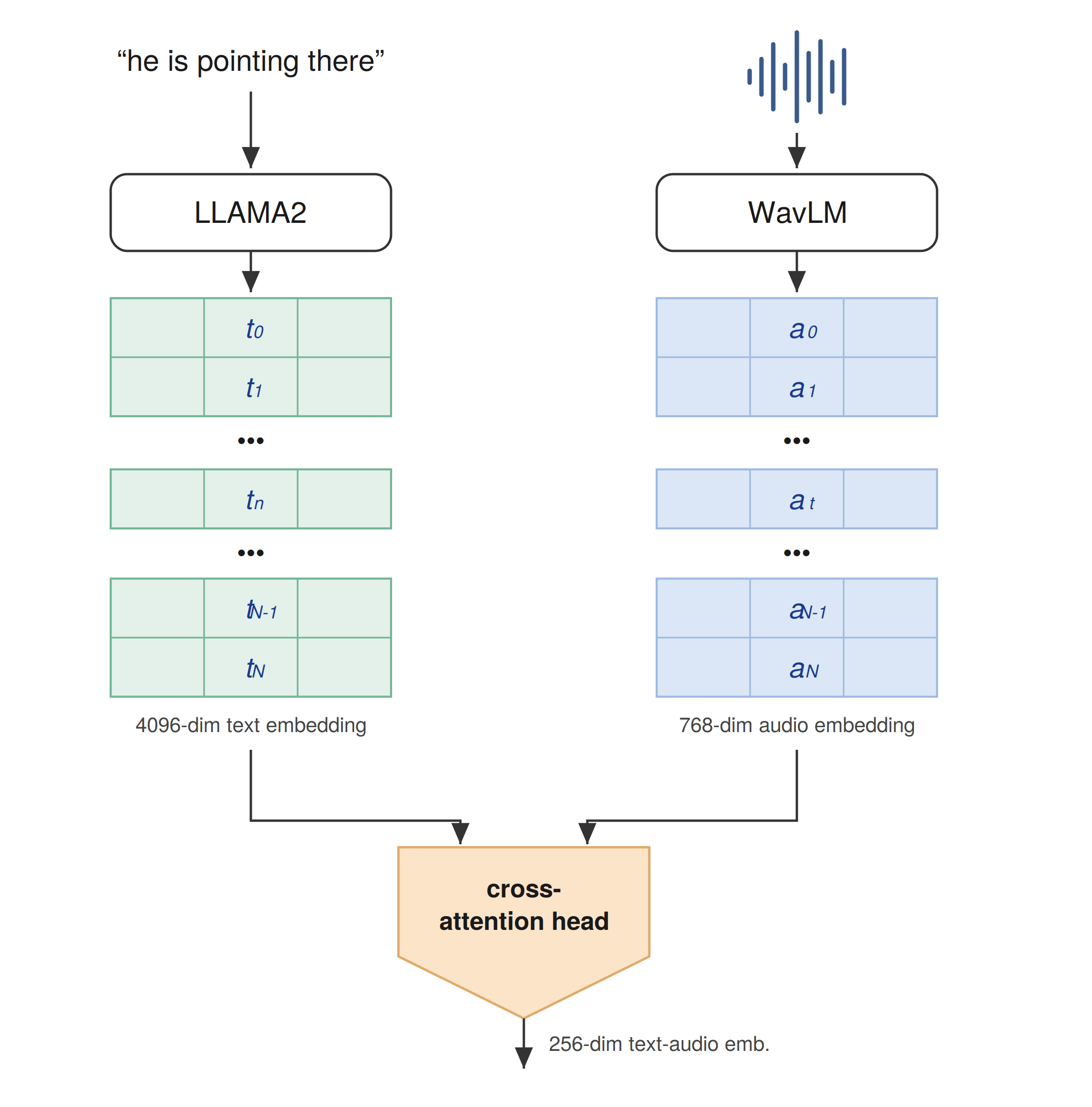}
  \caption{Multi-modal feature infusion through cross-attention, similar to LLaniMAtion~\cite{llanimation} }
  \label{fig:cross-attention}
\end{figure}

The multimodal-fusion stage (Fig.~\ref{fig:overview}, center) then aligns and combines the two streams. Before fusion, we align text to audio at the frame level following~\cite{llanimation}: each word embedding is repeated across the motion frames the word spans, and silent frames receive a zero vector, so that every motion frame carries a paired $(\text{audio}, \text{text})$ representation. We fuse the two streams with cross-attention (Fig.~\ref{fig:cross-attention}), in which one modality queries the other so that the relative contribution of prosody and semantics is reweighted by context:

\begin{equation}
  \mathrm{Attention}(Q, K, V) =
  \mathrm{softmax}\!\left( \frac{Q K^{\top}}{\sqrt{d}} \right) V,
\end{equation}
with text as queries $Q$ and audio as keys $K$ and values $V$ (or the reverse), and $d$ the key dimension. This allows the model to adaptively weight information from the two modalities depending on their temporal and contextual correspondence. We hypothesize that this context-dependent learned weighting is responsible for the realism
gain reported in Sec.~\ref{sec:exp}.

\subsection{Discrete Motion Representation}
\label{sec:tokenizer}
Besides semantic representations, the underlying motion representation also plays a central role in gesture generation. Although previous work primarily evaluates motion tokenizers based on reconstruction quality, it remains unclear how the choice of discretization affects the ability of the downstream transformer to model realistic gestures. To investigate this question, we compare two representative tokenization strategies while keeping all other components fixed.

Both tokenizers share the encoder--decoder design and the region-separated latent space, differing only in the quantization strategy. Consequently, any difference in downstream performance can be attributed to the discretization methods themselves.

\textbf{VQ-VAE.}
The learned-codebook tokenizer~\cite{vqvae} maps each latent to its nearest
codebook entry,
\begin{equation}
  z_q(x) = e_k,
  \qquad
  k = \arg\min_{i} \; \lVert z_e(x) - e_i \rVert_2 ,
\end{equation}
where $z_e(x)$ is the encoder output and $\{e_i\}$ the learned codebook.

\textbf{FSQ.}
Finite Scalar Quantization~\cite{fsq} instead bounds and rounds each latent
channel $i$ to a fixed set of $L_i$ levels,
\begin{equation}
  \hat{z} = \mathrm{round}\big( f(z) \big),
\end{equation}
where $f(\cdot)$ is a bounding function applied per channel. This defines an
implicit codebook of size $\prod_{i} L_i$ with no learned parameters and no
commitment loss. We use levels $[8, 6, 5]$, giving $240$ codes and a $26\!:\!1$
compression of the body-pose representation. Both quantizers propagate
gradients through the non-differentiable step with the straight-through
estimator~\cite{ste}:
\begin{equation}
  z_q(x) = z_e(x) + \mathrm{sg}\!\big[\, e_k - z_e(x) \,\big],
\end{equation}
where $\mathrm{sg}[\cdot]$ denotes the stop-gradient operator.

Keeping the encoder, decoder, and latent layout identical ensures that the influence of the quantization strategy can be analyzed independently of other architectural factors.

%

\subsection{Training Objectives}
\label{sec:training}

Training proceeds in two stages. We first train the motion tokenizer to learn a compact discrete representation of human motion, and subsequently  the gesture transformer to predict motion tokens from
multimodal audio--text features. The corresponding objectives are described below.

\subsubsection{Tokenizer objective}
\label{sec:training-tok}

Both tokenizers share a reconstruction term and two smoothness terms. The
reconstruction loss $\mathcal{L}_{\text{rec}}$ combines a geodesic loss on the
6D joint rotations with a $L_1$ loss on pose, while
$\mathcal{L}_{\text{vel}}$ and $\mathcal{L}_{\text{acc}}$ penalize differences
in the first and second temporal derivatives to encourage smooth motion:
\begin{equation}
  \mathcal{L}_{\text{vel}} = \lVert g' - \hat{g}' \rVert_1,
  \qquad
  \mathcal{L}_{\text{acc}} = \lVert g'' - \hat{g}'' \rVert_1,
\end{equation}
where $g$ and $\hat{g}$ are the ground-truth and reconstructed pose sequences.

The two tokenizers differ in their quantization strategy and associated regularization of the discrete latent space. 
Following EMAGE~\cite{emage}, the VQ-VAE~\cite{vqvae} tokenizer adds a
commitment loss that keeps encoder output close to their assigned codebook
entries:
\begin{equation}
  \mathcal{L}_{\text{tok}}^{\text{VQ}} =
  \mathcal{L}_{\text{rec}}
  + \mathcal{L}_{\text{vel}}
  + \mathcal{L}_{\text{acc}}
  + \big\lVert \mathrm{sg}[z] - q \big\rVert_2^2
  + \beta \big\lVert z - \mathrm{sg}[q] \big\rVert_2^2,
\end{equation}
where $z$ is the encoder output, $q$ its nearest codebook entry,
$\mathrm{sg}[\cdot]$ the stop-gradient operator and $\beta$ the commitment
coefficient.

The FSQ~\cite{fsq} tokenizer requires no commitment loss, because its scalar
quantizer has no learned codebook to align to; gradients pass through the
rounding step with the straight-through estimator~\cite{ste}, so the
stop-gradient is applied implicitly inside the quantizer rather than as an
explicit loss term. In its place, we add a mesh-level vertex loss that
supervises reconstruction on the body surface rather than only on joint
rotations:
\begin{equation}
  \mathcal{L}_{\text{tok}}^{\text{FSQ}} =
  \lambda_{\text{rec}}\,\mathcal{L}_{\text{rec}}
  + \lambda_{\text{vel}}\,\mathcal{L}_{\text{vel}}
  + \lambda_{\text{acc}}\,\mathcal{L}_{\text{acc}}
  + \mathcal{L}_{\text{ver}},
\end{equation}
with the vertex term
\begin{equation}
  \mathcal{L}_{\text{ver}} =
  \lambda_{v}^{\text{rec}} \lVert V - \hat{V} \rVert_2^2
  + \lambda_{v}^{\text{vel}} \lVert \dot{V} - \dot{\hat{V}} \rVert_1
  + \lambda_{v}^{\text{acc}} \lVert \ddot{V} - \ddot{\hat{V}} \rVert_1,
\end{equation}
where the vertices $V = \mathrm{SMPL\text{-}X}(g; \beta, \theta, \psi)$  and $\hat{V} = \mathrm{SMPL\text{-}X}(g'; \beta, \theta, \psi)$ are obtained by passing the ground truth and reconstructed pose parameters through the differentiable SMPL-X body model~\cite{smplx}, and $\dot{V}, \ddot{V}$ are vertex velocity and acceleration. In practice, we weight reconstruction by $1$ and each of the vertex, velocity, and acceleration terms by $20$, which we found necessary to recover fine-grained hand and finger motion.

\subsection{Transformer objective}
\label{sec:training-tf}

With the tokenizer frozen, the masked transformer is trained on two
objectives inherited from EMAGE~\cite{emage}. A masked-reconstruction loss
recovers the latent codes of randomly masked gesture frames,
\begin{equation}
  \mathcal{L}_{\text{mask}} = \lVert \hat{q}_{\text{mask}} - q \rVert,
\end{equation}
and the audio-conditioned pathway is supervised by a latent reconstruction
loss together with a cross-entropy classification loss over token identities,
\begin{equation}
  \mathcal{L}_{\text{gen}} =
  \lVert \hat{q}_{\text{gen}} - q \rVert
  - \sum_i y_i \log \hat{y}_i,
\end{equation}
where $y_i$ is the ground-truth token distribution and $\hat{y}_i$ the
predicted one. Together, these terms encourage accurate recovery of masked
gestures while promoting diverse synthesis aligned with the audio--text
input.


\section{Experiments}
\label{sec:exp}
Our pipeline consists of two sequentially trained models that are evaluated using task-specific metrics. The motion tokenizer is optimized to reconstruct human motion and is evaluated by reconstruction error and codebook utilization (Sec.~\ref{sec:exp-tok-eval}). The gesture generator is trained to predict motion tokens from fused audio–text representations and is evaluated by gesture realism, synchrony, and diversity (Sec.~\ref{sec:exp-gen-eval}). This separation is central to our hypothesis that a motion representation optimized for reconstruction is not necessarily optimal for downstream gesture generation.

\subsection{Setup}
\label{sec:exp-setup}

All experiments use BEAT2-standard~\cite{emage} ($27$ hours, $25$ speakers) with disjoint splits, using an $85\%/7.5\%/7.5\%$ train/validation/test partition. The single-speaker setting partitions Speaker~2 and provides a generalization ceiling; the multi-speaker setting partitions all 25 speakers with balanced per-speaker representation. We report three complementary metrics. \textbf{Fr\'echet Gesture Distance (FGD)}~\cite{fgd} measures realism by comparing the distributions of generated and real motion. \textbf{Beat Consistency (BC)}~\cite{bc} measures speech--motion synchrony, and \textbf{Diversity (L1)}~\cite{vae_gest} measures motion variation. 

For tokenizers in isolation, we additionally report \textbf{MSE (Mean squared error)}, \textbf{MPJPE (Mean Per-Joint Position Error)} measuring the Euclidean distance between joint positions obtained from reconstructed poses and ground-truth poses after applying the SMPL-X model, \textbf{MPVPE (Mean Per-Vertex Position Error)} measuring reconstruction accuracy of tokenizers, and \textbf{codebook perplexity} ~\cite{perplexity} measuring how uniformly codebook codes are utilized. MSE, MPJPE and MPVPE measure reconstruction fidelity at both the skeletal and mesh levels.

\subsection{Motion Tokenizer Evaluation}
\label{sec:exp-tok-eval}
 
To evaluate the tokenizer in isolation, we measure reconstruction fidelity and code utilization.
 
\subsubsection{Reconstruction quality.}
\begin{figure}[t]
  \centering
  \includegraphics[width=\linewidth]{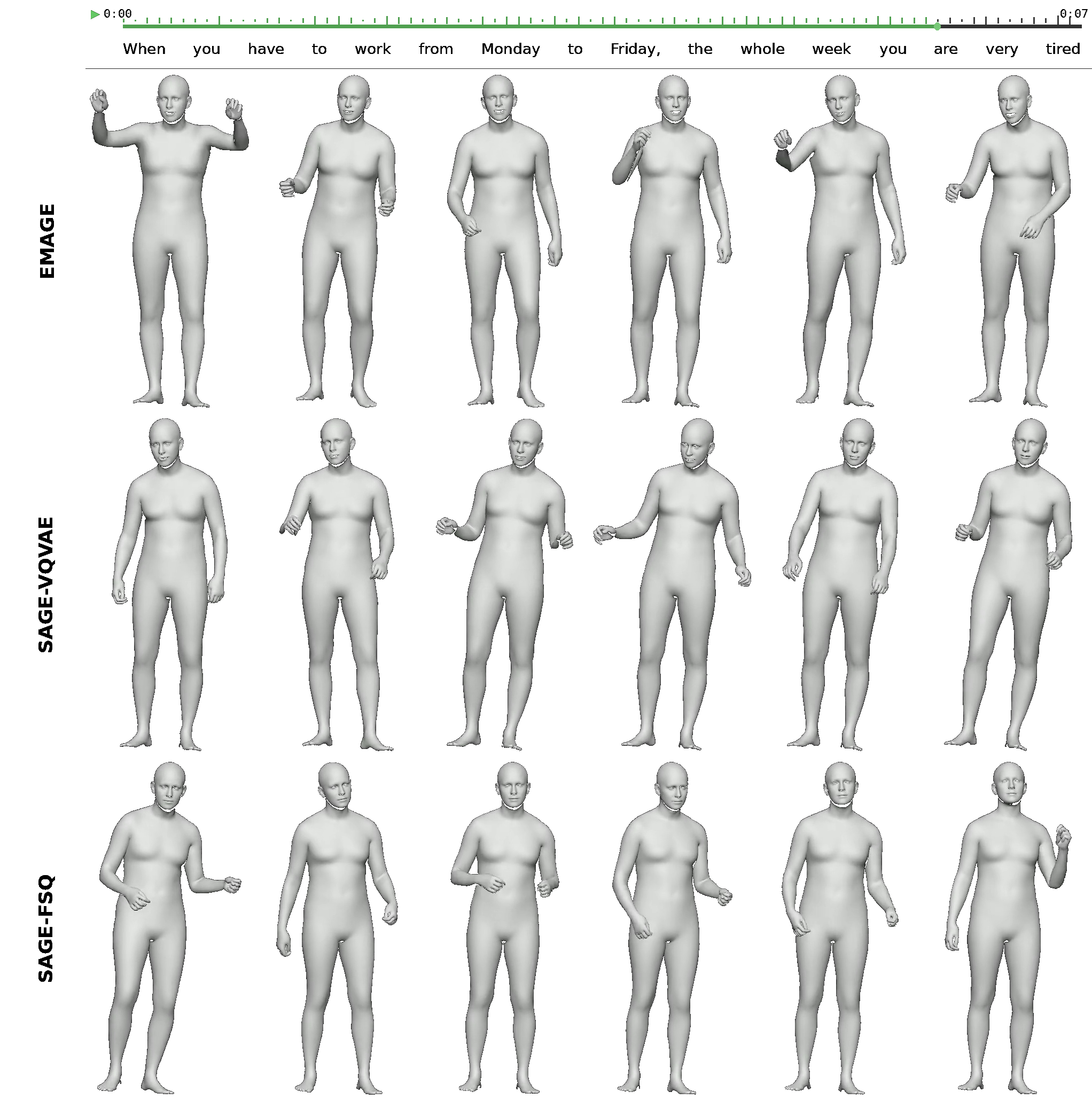}
 \caption{Qualitative comparison of generated gestures on BEAT2-standard (Speaker~2) for the utterance \textit{``When you have to work from Monday to Friday, the whole week you are very tired.''} Each row shows frames sampled uniformly over the same $7$-second clip for EMAGE (top), SAGE-VQVAE (center), and SAGE-FSQ (bottom).}
  \label{fig:qualcomp}
\end{figure}

(Table~\ref{tab:single_recon}) reports the reconstruction quality of the two variants for a single speaker. FSQ~\cite{fsq} outperforms VQ-VAE~\cite{vqvae} across body regions ($43.6\%$ lower vertex error on the hands and $42.1\%$ on the lower body) with the largest gains on the fine-grained hand and lower-body motion that semantic gestures depend on. Figure~\ref{fig:qualcomp} shows a qualitative example of an animation sequence.

\begin{table}[t]
  \centering
  \caption{Reconstruction quality, single-speaker (Speaker~2). MPVPE in mm.
  FSQ improves most metrics, with the largest gains on fine-grained hand and
  lower-body motion.}
  \label{tab:single_recon}
  \small
  \begin{tabular}{l l ccc}
    \toprule
    Region & Method & MSE\,$\downarrow$ & MPJPE\,$\downarrow$ & MPVPE\,$\downarrow$ \\
    \midrule
    \multirow{2}{*}{Hands}
      & VQ-VAE & 0.0237 & 0.0021 & 0.9072 \\
      & FSQ    & \textbf{0.0080} & \textbf{0.0012} & \textbf{0.5117} \\
    \midrule
    \multirow{2}{*}{Upper}
      & VQ-VAE & \textbf{0.0056} & 0.0474 & 35.277 \\
      & FSQ    & 0.0073 & \textbf{0.0381} & \textbf{27.893} \\
    \midrule
    \multirow{2}{*}{Lower}
      & VQ-VAE & 0.0054 & 0.0443 & 38.180 \\
      & FSQ    & \textbf{0.0039} & \textbf{0.0251} & \textbf{22.102} \\
    \bottomrule
  \end{tabular}
\end{table}

Table~\ref{tab:multi_recon} reports reconstruction quality when the FSQ tokenizer is trained on all 25 speakers (FSQ-multi speaker), compared to the same tokenizer trained on a single speaker (FSQ-single speaker). Despite the far greater variability of multi-speaker data, FSQ-multi stays close to the single-speaker model and even improves on it for the lower body. This indicates that FSQ's fixed, uniform quantization scales to many speakers with little reconstruction penalty, consistent with its near-uniform code utilization.

\begin{table}[t]
  \centering
  \caption{Multi-speaker robustness: FSQ maintains strong reconstruction performance when trained on data from multiple speakers.}
  \label{tab:multi_recon}
  \small
  \begin{tabular}{l l ccc}
    \toprule
    Region & Method & MSE\,$\downarrow$ & MPJPE\,$\downarrow$ & MPVPE\,$\downarrow$ \\
    \midrule
    \multirow{2}{*}{Hands}
      & FSQ (single speaker) & \textbf{0.0080} & \textbf{0.0012} & \textbf{0.5117} \\
      & FSQ (multi speaker) &  0.0109 & 0.0014 & 0.6187 \\
    \midrule
    \multirow{2}{*}{Upper}
      & FSQ (single speaker) & \textbf{0.0073} & 0.0381 & \textbf{27.893} \\
      & FSQ (multi speaker) & 0.0079 & \textbf{0.0024} & 47.3551 \\
    \midrule
    \multirow{2}{*}{Lower}
      & FSQ (single speaker) & 0.0039 & 0.0251 & 22.102 \\
      & FSQ (multi speaker) & \textbf{0.003} & \textbf{0.0181} & \textbf{16.0436} \\
    \bottomrule
  \end{tabular}
\end{table}

\subsubsection{Codebook utilization.} 
FSQ achieves $2$--$3\times$ higher perplexity ~\cite{perplexity} than VQ-VAE
(Table~\ref{tab:ppl}), meaning its scalar discretization spreads usage uniformly across codes and avoids the under utilization and collapse to which learned codebooks are prone. Considering reconstruction quality and codebook utilization alone, FSQ therefore clearly outperforms VQ-VAE.
 
\begin{table}[t]
  \centering
  \caption{Codebook perplexity: FSQ's scalar discretization yields $2$--$3\times$ higher perplexity, indicating significantly better utilization of the discrete codebook space.}
  \label{tab:ppl}
  \small
  \begin{tabular}{l cc}
    \toprule
    Region & VQ-VAE & FSQ \\
    \midrule
    Hands & 31.52 & \textbf{102.37} \\
    Upper & 62.83 & \textbf{139.12} \\
    Lower & 62.58 & \textbf{136.20} \\
    \bottomrule
  \end{tabular}
\end{table}

\subsection{Gesture Generation Evaluation}
\label{sec:exp-gen-eval}
 
To evaluate the gesture generator, we compare our proposed SAGE model against EMAGE~\cite{emage} and other state-of-the-art co-speech gesture models (Table~\ref{tab:main}). We report results on BEAT2-Standard Speaker~2 with an $85\%/7.5\%/7.5\%$ train/val/test split, and evaluate both SAGE variants, which share the same frozen foundation-model encoders and cross-attention fusion and differ only in their motion tokenizer. With VQ-VAE, SAGE attains the best FGD ~\cite{fgd} of all compared methods ($0.53$), lowering FGD by $3.6\%$ over our multimodal EMAGE baseline and thus achieving the highest motion realism while remaining competitive on speech--motion synchrony (BC).

With FSQ, SAGE trades realism for variation: FGD rises to $0.72$, while both synchrony (BC $0.78$) and diversity (L1 $11.86$) exceed the VQ-VAE variant. This contrast is not a tuning artifact but a preview of the tokenizer trade-off we analyze in the ablation studies (Sec.~\ref{sec:exp-ablation}), where VQ-VAE favors realism and FSQ favors diversity and synchrony, rather than a single dominant configuration. The ablation studies that follow decompose these gains.

\begin{table}[t]
  \centering
  \caption{Comparison on BEAT2: Comparison with state-of-the-art methods trained on BEAT2-standard Speaker 2. SAGE attains the best FGD, indicating the highest motion realism, while remaining competitive on speech--motion synchrony (BC) and diversity (L1).}

  \label{tab:main}
  \small 
  \begin{tabular}{l ccc}
    \toprule
    Model & FGD\,$\downarrow$ & BC\,$\uparrow$ & L1\,$\uparrow$ \\
    \midrule
    CaMN~\cite{beat}                     & 0.60 & 0.71 & 9.97 \\
    Disco~\cite{disco}     & 0.94 & 0.64 & 9.91 \\
    ReMoDiffuse~\cite{remodiffuse}       & 0.70 & 0.82 & 12.46 \\
    EMAGE~\cite{emage}                 & 0.55 & \textbf{0.77} & \textbf{13.06} \\
    \textbf{SAGE (VQ-VAE)}                 & \textbf{0.53} & 0.75 & 11.57 \\
    \textbf{SAGE (FSQ)}                 & 0.72 & 0.78 & 11.86 \\
  \end{tabular}
\end{table}

\subsection{Ablation studies}
\label{sec:exp-ablation}
 
We isolate the contribution of each component, changing one factor at a time: the frozen encoders, the fusion strategy, and the motion tokenizer.
 
\subsubsection{Effect of pretrained foundation models.} Table~\ref{tab:enc} shows that replacing the trainable audio encoder with
frozen WavLM~\cite{wavlm}, while holding the modality and tokenizer fixed,
lowers FGD ~\cite{fgd} from $0.69$ to $0.61$ ($11.6\%$) and raises diversity from $9.89$ to $12.25$. Under a hard synchrony constraint ($\mathrm{BC} \geq 0.75$) the gain is $7.2\%$ (FGD $0.64$). The improvement is therefore not bought at the cost of synchrony.
 
\begin{table}[t]
  \centering
  \caption{Frozen WavLM vs. trainable audio encoder (single modality, VQ-VAE, Speaker~2). Frozen embeddings improve realism and diversity, with and without a synchrony constraint.}
  \label{tab:enc}
  \small
  \begin{tabular}{l ccc}
    \toprule
    Encoder & FGD\,$\downarrow$ & BC\,$\uparrow$ & L1\,$\uparrow$ \\
    \midrule
    \multicolumn{4}{l}{\textit{Unconstrained}} \\
    EMAGE (Trainable audio encoder) & 0.69 & \textbf{0.78} & 9.89 \\
    SAGE (WavLM audio encoder)      & \textbf{0.61} & 0.65 & \textbf{12.25} \\
    \midrule
    \multicolumn{4}{l}{\textit{Constrained} ($\mathrm{BC} \geq 0.75$)} \\
    EMAGE (Trainable audio encoder) & 0.69 & 0.78 & 9.89 \\
    SAGE (WavLM audio encoder)      & \textbf{0.64} & 0.77 & \textbf{10.69} \\
    \bottomrule
  \end{tabular}
\end{table}

\subsubsection{Effect of cross-attention fusion.} Table~\ref{tab:fusion} compares the proposed cross-attention fusion against simple concatenation and against either modality alone. Cross-attention fusion outperforms all other approaches, confirming that prosody and semantics are complementary rather than redundant. The proposed cross-attention gives the lowest FGD ~\cite{fgd}, $0.53$ while holding BC ~\cite{bc} at $0.76$.
 
\begin{table}[t]
  \centering
  \caption{Fusion strategies (frozen encoders, VQ-VAE, Speaker~2, no
  synchrony constraint). Improvement is FGD relative to the WavLM audio-only
  baseline.}
  \label{tab:fusion}
  \small
  \begin{tabular}{l cccc}
    \toprule
    Model Variant & FGD\,$\downarrow$ & BC\,$\uparrow$ & L1\,$\uparrow$ \\
    \midrule
    EMAGE (trainable audio encoder)   & 0.69 & 0.78 & 9.89 \\
    EMAGE ( trainable text-audio encoder)   & 0.55 & 0.78 & \textbf{13.06} \\
    Audio encoder (WavLM)   & 0.61 & 0.65 & 12.25 \\
    Text encoder (Llama2)   & 0.66 & 0.77 & 9.80 \\
    Concatenation (text-audio)        & 0.59 & \textbf{0.78} & 10.53 \\
    Cross-attention (text-audio)      & \textbf{0.53} & 0.75 & 11.57 \\
    \bottomrule
  \end{tabular}
\end{table}
 
\subsubsection{Effect of the motion tokenizer.} 
This ablation isolates the effect of the discrete motion representation on
generation, comparing VQ-VAE against FSQ across input modalities
(Table~\ref{tab:quant}). The result is counterintuitive, so we state it
plainly: \emph{the tokenizer that reconstructs motion better produces worse gestures.} Although FSQ reconstructs motion more accurately than VQ-VAE (Table~\ref{tab:single_recon}), the ranking inverts at generation time. Across every modality, decoding through VQ-VAE yields more realistic gestures (FGD $9$--$25\%$ lower) while FSQ yields more diverse ones (L1 $11$--$35\%$ higher). The direction is consistent across configurations, which is why we read it as structural rather than as a tuning artifact, and why the tokenizer must be judged inside the generator, not by reconstruction alone. 
\begin{table}[t]
  \centering
  \caption{Effect of quantizer and input modality on gesture generation (Speaker~2, no synchrony constraint). While VQ-VAE consistently achieves lower FGD, FSQ produces higher gesture diversity, despite outperforming VQ-VAE in motion reconstruction (Table~\ref{tab:single_recon}).}
  \label{tab:quant}
  \small
  \begin{tabular}{l l ccc}
    \toprule
    Modality & Tok. & FGD\,$\downarrow$ & BC\,$\uparrow$ & L1\,$\uparrow$ \\
    \midrule
    \multirow{2}{*}{Audio (Trainable)}
      & VQ-VAE (EMAGE) & \textbf{0.69} & 0.78 & 9.89 \\
      & FSQ    & 0.83 & 0.77 & \textbf{11.39} \\
    \midrule
    \multirow{2}{*}{Audio (WavLM)}
      & VQ-VAE & \textbf{0.61} & 0.65 & \textbf{12.25} \\
      & FSQ    & 0.83 & 0.78 & 10.56 \\
    \midrule
    \multirow{2}{*}{Text (Llama2)}
      & VQ-VAE & \textbf{0.66} & 0.77 & 9.80 \\
      & FSQ    & 0.73 & 0.79 & \textbf{11.63} \\
    \midrule
    \multirow{2}{*}{Concatenation}
      & VQ-VAE & \textbf{0.59} & 0.78 & 9.93 \\
      & FSQ    & 0.77 & 0.77 & \textbf{12.27} \\
    \midrule
    \multirow{2}{*}{Cross-attention}
      & VQ-VAE & \textbf{0.53} & 0.75 & 11.57 \\
      & FSQ    & 0.72 & 0.78 & \textbf{11.86} \\
    \bottomrule
  \end{tabular}
\end{table}
 
We attribute this to a tension between \emph{information preservation} and
\emph{pattern learnability}. FSQ's uniform, high-entropy codes preserve detail (hence the reconstruction win) but present the transformer with sequences in which many next tokens are near-equally plausible, a weak learning signal. VQ-VAE's skewed, low-entropy codes discard detail but make some tokens reliably follow others, which a transformer exploits. For sequence \emph{generation}, learnability appears to matter more than fidelity.


\section{Discussion}
\label{sec:discussion}
Our experiments point to two complementary factors that limit semantic gesture generation, and our work addresses both, showing that improving either alone is insufficient. First, semantic knowledge is difficult to acquire from the limited amount of paired gesture data, but can be transferred effectively from pretrained foundation models. Second, the choice of discrete motion representation influences not only reconstruction fidelity but also the learnability of gesture patterns. Together these yield gestures that more faithfully reflect the meaning of speech, such as tracing an object's shape, pointing to a referent, or lifting a hand to convey growth, rather than merely echoing its rhythm. By exposing the realism--latency trade-off between tokenizers, our work also offers a principled choice between VQ-VAE for offline, realism-first synthesis and FSQ as a step toward real-time, on-device generation. We discuss these factors in detail below.

\paragraph{Motion reconstruction and gesture generation have different objectives.} 
Our experiments reveal a previously overlooked trade-off between motion reconstruction and gesture generation: in discrete sequence generation, the representation that best preserves information is not necessarily the one a model can most easily learn from. FSQ~\cite{fsq} retains more information in the latent representation through the tokenization bottleneck and so reconstructs accurately, but its uniform, high-entropy code sequences offer the transformer a weak predictive signal. VQ-VAE~\cite{vqvae} discards information through its skewed, low-entropy codebook, yet that same skew makes gesture patterns more predictable. Practitioners should therefore select the quantizer by application, i.e.\ VQ-VAE for offline realism, FSQ for real-time, diversity-sensitive, or stability-sensitive settings, rather than assuming that better reconstruction implies better generation. The principle plausibly extends to other discrete sequence-generation domains, though confirming this would require analysis of the transformer's learning dynamics across representations.

\paragraph{Interpreting the benefit of pretrained representations.}
The observed realism improvements suggest that the limited size of current gesture datasets is a major bottleneck for learning semantic representations. Rather than learning these representations from the 27 hours of paired motion data available in BEAT2, our approach transfers them from large pretrained speech and language models trained on substantially larger corpora. Specifically, WavLM~\cite{wavlm}, trained by self-supervised masked prediction on $960$ hours of speech, provides rich speech representations that capture acoustic and prosodic information, while Llama2~\cite{llama2} provides contextual language representations encoding semantic relationships. Together they provide complementary information that is difficult to learn from the available gesture data alone.

\paragraph{Multimodal complementarity.}
The consistent improvements obtained by combining speech and text indicate that the two modalities provide complementary information for gesture generation. While speech predominantly conveys timing, rhythm, and emphasis, textual representations provide semantic context that is largely absent from the acoustic signal. The additional gains obtained with cross-attention suggest that adaptively weighting these modalities is more effective than static feature fusion

\paragraph{Limitations.}
Several limitations qualify these conclusions, each pointing to a concrete
next step.
\emph{(i)~Realism--diversity trade-off.} Neither tokenizer optimizes both
objectives. Continuous tokens with post-hoc diffusion refinement, as in
COSMOS~\cite{cosmos} for vision, offer a plausible middle ground that
preserves efficiency while recovering realism.
\emph{(ii)~Efficiency not benchmarked.} FSQ's efficiency advantage is argued
from its mechanism but not measured in wall-clock time or memory; direct
benchmarks would strengthen claims about real-time suitability.
\emph{(iii)~Tokenizer comparison is incomplete.} The multi-speaker evaluation
covers FSQ only, because the VQ-VAE multi-speaker baseline is unavailable, so
we cannot say whether learned codebook adaptation helps or hurts cross-speaker
robustness.
\emph{(iv)~Metric validity.} FGD, BC, and Diversity correlate only moderately
with human perception, as documented by the GENEA challenge~\cite{genea}; a
perceptual study with human raters would reveal whether the metric gains
translate into perceptual gains and would expose failure modes invisible to automated metrics.

\section{Conclusion}
\label{sec:conclusion}
We presented SAGE, a framework for semantic co-speech gesture generation that transfers semantic representations from pretrained foundation models and investigates the role of discrete motion representations. Our experiments show that transferring semantic priors improves gesture realism while preserving speech synchrony, and reveal that better motion reconstruction does not necessarily translate into better gesture generation. Together, these findings suggest that future progress in semantic gesture generation depends not only on stronger generators, but also on advances in both semantic and motion representations.

\begin{acks}
This work has partly been funded by the BMFTR - Federal Ministry of Research, Technology
and Space (project REFRAME, grant no.\ 01IS24073A) and the European Commission (Horizon Europe project Luminous, grant no.\ 10113572).
\end{acks}

\bibliographystyle{ACM-Reference-Format}
\bibliography{cvmp}

\end{document}